\documentclass[10pt,conference]{IEEEtran}
\usepackage{cite}
\ifCLASSINFOpdf
   \usepackage[pdftex]{graphicx}
   \graphicspath{{figs/}}
   \DeclareGraphicsExtensions{.pdf,.jpeg,.png}
\else
   \usepackage[dvips]{graphicx}
   \graphicspath{{../figs/}}
   \DeclareGraphicsExtensions{.eps}
\fi

\usepackage{eso-pic}
\AddToShipoutPictureBG*{%
  \AtPageLowerLeft{\raisebox{4mm}{\makebox[\paperwidth]{\parbox{0.85\paperwidth}{\scriptsize\centering
  \copyright~2026 IEEE. Personal use of this material is permitted. Permission from IEEE must be obtained for all other uses,
  in any current or future media, including reprinting/republishing this material for advertising or promotional purposes,
  creating new collective works, for resale or redistribution to servers or lists, or reuse of any copyrighted component
  of this work in other works. Published in SIBGRAPI 2026, DOI: 10.1109/SIBGRAPI72550.2026.11799134}}}}}

\usepackage[cmex10]{amsmath}
\usepackage{amsthm}
\usepackage{amsfonts}
\usepackage{amssymb}
\usepackage{multirow}
 \usepackage{booktabs}

\usepackage{xcolor}
\usepackage{algorithmic}
\usepackage{array}
\usepackage{microtype}

\ifCLASSOPTIONcompsoc
  \usepackage[caption=false,font=normalsize,labelfont=sf,textfont=sf]{subfig}
\else
  \usepackage[caption=false,font=footnotesize]{subfig}
\fi

\usepackage{url}
\newif\iffinal
\finaltrue
\newcommand{\cmtid}{94}

\iffinal
\else
\usepackage[switch]{lineno}
\fi

\newcommand{\revision}[1]{\textcolor{black}{#1}}

\begin{document}

\title{Text-Bridged Contrastive Pretraining with Privileged CT Information for Chest Radiographs}

\iffinal


%
\author{\IEEEauthorblockN{João Renato Ribeiro Manesco, 
Yasmin Rodrigues Sobrinho, 
Gabriel Lino Garcia, \\
Luiz Carlos Marques Junior, 
João Paulo Papa
}
\IEEEauthorblockA{
School of Sciences,
São Paulo State University (UNESP),
Bauru - SP, Brazil\\ Email: \{joao.r.manesco, yasmin.sobrinho, gabriel.lino, luiz.c.marques-junior, joao.papa\}@unesp.br}
}
\else
  \author{SIBGRAPI Paper ID: \cmtid \\ }
  \linenumbers
\fi

\maketitle

\begin{abstract}
Chest radiography is one of the most widely used diagnostic imaging modalities in clinical practice, yet \revision{multimodal representation learning from chest X-ray (CXR) images and radiology reports} remains fundamentally limited by the projection nature of radiographs. Findings that are subtle or inconclusive in a radiograph may be more clearly resolved in computed tomography (CT), which provides full volumetric information. In this work, we propose a tri-modal contrastive pretraining framework that uses CT as privileged supervision to enrich CXR representations, while requiring only CXR at inference time. \revision{Our main idea is to use the radiology report as a semantic bridge between CT and CXR-specific representation spaces, where, by aligning the text embeddings each encoder derives from the same report,} volumetric semantics can propagate into the radiograph encoder without requiring direct CT-to-CXR image alignment.
We additionally identify a distribution gap introduced by synthetic digitally reconstructed radiographs used during pretraining and show that gradient reversal improves transfer to real clinical radiographs in the zero-shot setting. On the BRAX benchmark, the proposed full model achieves the best zero-shot performance among all evaluated methods, improving mAP from 0.6649 to 0.6744 and AUC from 0.6118 to 0.6416 over BioViL-T, while the bridge-only variant achieves the strongest fine-tuned AUC of 0.7511. These results show that CT-privileged, text-bridged pretraining is an effective and deployment-friendly strategy for learning representations from chest radiographs. Code and pretrained weights are available at \url{https://github.com/jrjoaorenato/TextBridge-CT2CXR}.
\end{abstract}

\IEEEpeerreviewmaketitle

\section{Introduction}
\label{s.introduction}
The field of medical image analysis has seen significant advancements over the years, creating and improving the range of tools available for clinical diagnosis, with different modalities providing complementary information about the same anatomy. Chest radiography (CXR) is one of the most commonly used diagnostic exams in modern medicine, providing a fast, inexpensive, and low-radiation-dose examination, which, in turn, makes it the standard for thoracic screening and monitoring~\cite{ccalli2021deep, elstob2016diagnostic}. However, radiographs are usually limited by the projection of a three-dimensional structure onto a single plane, which leads to anatomical overlap and loss of spatial information~\cite{haidekker2013x}. Computed tomography (CT) addresses this by providing full volumetric reconstructions of the thorax with quantifiable contrast in Hounsfield units, which enables a precise characterization of structures that are ambiguous or invisible in a radiograph~\cite{pulumati2023technological}. This complementarity is routinely exploited in clinical practice, where findings that remain ambiguous on a radiograph, including venous catheter trajectories, early pulmonary nodules, and interstitial patterns, are resolved with diagnostic certainty through CT~\cite{chen2019synergistic}.

Despite this complementarity, deploying multimodal models in practice is not as simple. Deep learning models trained on data from one institution or acquisition protocol frequently fail to generalize when applied to data from another, a problem known as domain shift~\cite{szumel2024impact, cohen2020limits}. Domain adaptation methods have been proposed to address this by aligning source and target distributions in a shared feature space~\cite{csurka2017domain, guan2021domain} and have consistently improved performance on medical imaging tasks. However, domain adaptation operates within a single modality, and while it can reduce distributional discrepancies between datasets, it cannot recover structural information that a 2D projection lacks. Even after correcting for domain shift, certain anatomical structures still remain ambiguous in chest radiographs due to the fundamental limitations of projection imaging.

The natural direction is therefore to use the CT during training to enrich radiograph representations with volumetric information. Several recent works have explored multimodal alignment between CT and radiographs, including CT-Xpert~\cite{cao2024bootstrapping} and X2CT-CLIP~\cite{you2025x2ct}, which align representations across modalities for tasks in which both modalities are available. More broadly, contrastive vision-language models such as CLIP~\cite{radford2021learning} and their medical counterparts, CXR-CLIP~\cite{you2023cxr} and CT-CLIP~\cite{hamamci2024developing}, have demonstrated that rich, transferable representations can be learned by aligning images and text in a shared embedding space. Approaches such as ImageBind~\cite{girdhar2023imagebind} have further shown that contrastive learning can bind multiple modalities together using a common anchor. However, these works either require all modalities at inference or do not explicitly formalize the role of one modality as privileged supervision for another, a distinction that is critical for practical deployment in settings where only radiographs are available.

\revision{Our approach directly addresses this exact gap by proposing to use} CT exclusively as a source of privileged supervision during pretraining, following the framework of Learning Using Privileged Information (LUPI)~\cite{pechyony2010theory}, where richer signals are available during training but unavailable at inference. In this case, CT shapes the geometry of the radiograph embedding space through a shared contrastive objective, allowing the radiograph encoder to internalize volumetric semantics without any CT dependency in the deployed model.

We hypothesize that a chest radiograph encoder, exposed during pretraining to paired CT volumes and radiology reports, will learn representations that are more diagnostically discriminative than those of one trained on radiographs alone. The central mechanism enabling this is a text bridge, in which radiology reports describe both modalities in the same textual description, providing a natural semantic anchor. By aligning CT and radiograph report embeddings from the same patient within a shared contrastive space, volumetric semantics propagate into the radiograph encoder without requiring direct image-to-image alignment across modalities, a comparison that is ill-posed given the large distributional gap between real radiographs and CT projections~\cite{you2025x2ct}.

To validate this hypothesis, we propose a tri-modal contrastive pretraining framework that jointly aligns chest radiographs, CT volumes, and paired radiology reports. We further identify a domain shift problem introduced by synthetic digitally reconstructed radiographs present in the pretraining data and show that a gradient reversal strategy~\cite{ganin_domain-adversarial_2016} recovers performance on real radiographs. The framework is evaluated on the BRAX dataset~\cite{reis2022brax} under both zero-shot and fine-tuning protocols, showing consistent improvements over radiograph-only pretraining baselines.

Thus, the main contributions of this paper are: (i) a tri-modal contrastive pretraining framework that uses CT as privileged supervision for CXR representation learning, while requiring only CXR at inference time;  (ii) an empirical analysis showing that direct CT-to-CXR image alignment is less effective than inducing cross-modal correspondence through a shared text bridge; (iii) a domain adversarial correction for the distribution gap introduced by synthetic digitally reconstructed radiographs during pretraining, recovering zero-shot generalization to real clinical radiographs; and (iv) a new zero-shot state of the art on BRAX, that surpasses other baselines on both mAP and AUC, and has the bridge-only variant achieving the strongest fine-tuned AUC among all configurations.

\section{Related Works}
\label{s.related}
Pairing of radiographs with free-text reports, pioneered by CLIP~\cite{radford2021learning}, has produced a fast-growing family of CXR foundation models. BiomedVLP~\cite{boecking2022making} introduced contrastive image-report pretraining tuned to medical text, and MedCLIP~\cite{wang2022medclip} relaxed the strict pairing assumption to scale beyond aligned corpora. More recent efforts include CXR-CLIP~\cite{you2023cxr}, which we adopt as our radiograph backbone, and BioViL-T~\cite{bannur2023biovilt}, which exploits longitudinal CXR pairs. Common to all of these is that the second modality is always text, even though radiology reports describe findings rooted in 3D anatomy, the underlying volumetric signal is never seen by the model.

A second line of work explicitly addresses the dimensional gap between CT and CXR. X2CT-CLIP~\cite{you2025x2ct} aligns CT volumes, radiographs, and reports in a contrastive space, but targets multi-abnormality detection in CT given a paired radiograph at inference, not radiograph-only deployment. CT-CLIP~\cite{hamamci2024developing} establishes a strong 3D CT vision-language baseline but does not propagate its representations back to a 2D radiograph encoder. Cao et al.~\cite{cao2024bootstrapping} distill knowledge from CXR expert models into a CT understanding model, the reverse direction of our problem. The LUPI framework~\cite{vapnik2009new,pechyony2010theory,hoffman2016learning} formalizes the use of richer modalities as training-only supervision, and has seen application in intra-modal medical imaging settings, but the 3D-to-2D jump from CT volumes to chest radiographs remains largely unexplored within this formalism.

Our framework closes this gap by using CT exclusively as training-time privileged supervision, mediating the cross-modal coupling through a shared radiology report, and validating on BRAX~\cite{reis2022brax}, a large-scale Brazilian CXR benchmark that remains underexplored in the foundation model literature.

\section{Proposed Method}
\label{s.proposed}
\begin{figure*}[ht!]
\centering
\includegraphics[width=.91\linewidth]{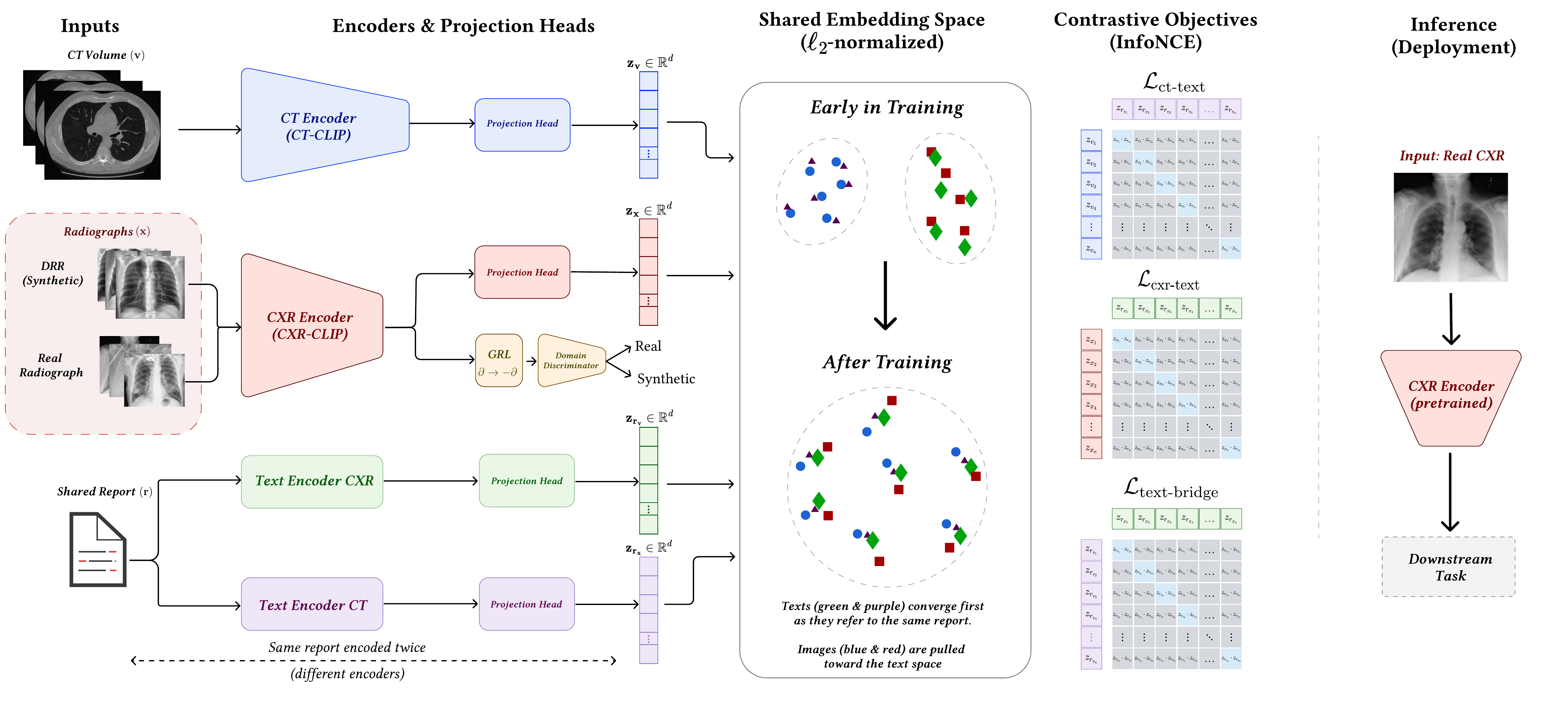}
\caption{Overview of the proposed tri-modal contrastive pretraining framework. During pretraining, CT volumes, chest radiographs, and paired radiology reports are projected into a shared embedding space through modality-specific encoders and learned projection heads. \revision{Three InfoNCE objectives align representations within and across modalities, alongside a gradient-reversal-based domain-adversarial term that enforces} domain-invariant radiograph features to mitigate the distributional gap introduced by synthetic DRRs. At inference, only the radiograph encoder is used.}
\label{fig:architecture}
\end{figure*}

We propose a tri-modal contrastive pretraining framework that aligns chest radiographs, CT volumes, and paired radiology reports in a shared embedding space. The central idea is to use CT as privileged information during pretraining, shaping the geometry of the radiograph encoder without introducing any CT dependency at inference. Figure~\ref{fig:architecture} illustrates the overall framework, \revision{including this asymmetry between training and inference. In this case, pretraining is multimodal, jointly consuming CT volumes, radiographs, and reports, meanwhile, at the inference stage, the model discards the CT and text branches, retaining the CXR encoder, which produces the embedding $z_x$ used downstream.}

The pretraining data is CT-RATE~\cite{hamamci2024developing}, a large-scale dataset in which each CT volume $v$ is paired with a digitally reconstructed radiograph (DRR) $x$, a synthetic projection generated by ray-casting the CT volume, and a single shared radiology report $r$ describing the findings of both. The system therefore processes triplets $(v, x, r)$ \revision{exclusively during pretraining}, in which the shared report serves as the semantic bridge between the two imaging modalities. \revision{Downstream evaluation instead relies on real CXR images annotated with BRAX's categorical multi-label findings, rather than the free-text reports used during pretraining.}

For the radiograph encoder, we adopt CXR-CLIP~\cite{you2023cxr}, a ResNet-50 pretrained on large-scale radiograph-report pairs, producing a normalized embedding $\mathbf{z}_x \in \mathbb{R}^d$. The CT encoder follows CT-CLIP~\cite{hamamci2024developing}\revision{, whose visual backbone (CTViT) is} a hierarchical vision transformer trained on CT volumes that produces $\mathbf{z}_v \in \mathbb{R}^d$. The shared report $r$ is encoded twice, once by BiomedVLP-CXR-BERT~\cite{boecking2022making}, used by CT-CLIP, producing $\mathbf{z}_{r_v}$, and once by Bio-ClinicalBERT~\cite{alsentzer2019publicly}, used by CXR-CLIP, producing $\mathbf{z}_{r_x}$. These backbones are optimized asymmetrically: the CT-CLIP components\revision{ (CTViT and BiomedVLP-CXR-BERT)} remain mostly frozen, with only their last transformer layers unfrozen, while the CXR-CLIP components\revision{ (the ResNet-50 encoder and Bio-ClinicalBERT)} are fully optimized in every pretraining variant. All embeddings are $\ell_2$-normalized and reside in the same projection space of dimension $d=512$.Training is driven by three symmetric InfoNCE objectives~\cite{oord2018representation} over a batch of N triplets, each defined as:

\begin{equation}
    \text{InfoNCE}(\mathbf{Z}_a, \mathbf{Z}_b) = \frac{1}{2}\left[\text{CE}\!\left(\frac{\mathbf{Z}_a \mathbf{Z}_b^\top}{\tau}, \mathbf{I}\right) + \text{CE}\!\left(\frac{\mathbf{Z}_b \mathbf{Z}_a^\top}{\tau}, \mathbf{I}\right)\right],
\end{equation}

\noindent where $\mathbf{Z}_a, \mathbf{Z}_b \in \mathbb{R}^{N \times d}$ are row-stacked normalized embeddings, $\tau$ is a learnable temperature, and $\mathbf{I}$ is the identity permutation enforcing same-patient pairs as positives. Each objective maintains an independent temperature, $\tau_v$ for $\mathcal{L}_{\text{ct-text}}$, $\tau_x$ for $\mathcal{L}_{\text{cxr-text}}$, and $\tau_b$ for $\mathcal{L}_{\text{text-bridge}}$, all optimized jointly via backpropagation.

\begin{equation}
    \mathcal{L}_{\text{ct-text}} = \text{InfoNCE}(\revision{\mathbf{Z}_v, \mathbf{Z}_{r_v}}), \quad \mathcal{L}_{\text{cxr-text}} = \text{InfoNCE}(\revision{\mathbf{Z}_x, \mathbf{Z}_{r_x}}).
\end{equation}
And the most critical component is the text bridge, which aligns the two text encoder representations of the same shared report:

\begin{equation}
    \mathcal{L}_{\text{text-bridge}} = \text{InfoNCE}(\mathbf{Z}_{r_v}, \mathbf{Z}_{r_x}).
\end{equation}

Since both text encoders process the same report but reside in different embedding spaces, one aligned to CT, the other to radiographs, pulling them together forces the two image embedding spaces into semantic correspondence. Volumetric semantics then propagate into the radiograph encoder through $\mathcal{L}_{\text{cxr-text}}$, without requiring direct image-to-image comparability across modalities. 

\subsection{Distribution Alignment via Gradient Reversal}
Since the radiographs in CT-RATE are DRRs synthesized from CT volumes, they differ from real clinical radiographs in contrast, texture, and noise characteristics. This distributional gap is inherent to the dataset design and can degrade performance when the pretrained radiograph encoder is evaluated on real radiograph benchmarks. To address this, we incorporate a gradient reversal layer (GRL) following the DANN framework~\cite{ganin_domain-adversarial_2016}.


The GRL is a parameter-free module that implements an identity transformation in the forward pass and multiplies the gradient by $-\alpha$ in the backward pass. Following Ganin et al.~\cite{ganin_domain-adversarial_2016}, it is formally defined as a pseudo-function $\mathcal{R}_\alpha$ satisfying:

\begin{equation}
    \mathcal{R}_\alpha(\mathbf{z}_x) = \mathbf{z}_x, \qquad
    \frac{d\mathcal{R}_\alpha}{d\mathbf{z}_x} = -\alpha\,\mathbf{I}
\end{equation}

\noindent where, in this case, $\mathbf{z}_x \in \mathbb{R}^d$ is the radiograph embedding, $\alpha \in \mathbb{R}_{+}$ is the reversal strength fixed at $\alpha = 0.1$, and $\mathbf{I} \in \mathbb{R}^{d \times d}$ is the identity matrix. The domain discriminator $D_x$ is a two-layer MLP trained on top of $\mathcal{R}_\alpha(\mathbf{z}_x)$ to distinguish real radiographs from synthetic DRRs via binary cross-entropy:

\begin{equation}
    \mathcal{L}_{\text{adv}} = -\mathbb{E}\!\left[d\log D_x(\mathbf{z}_x) 
    + (1-d)\log\!\left(1 - D_x(\mathbf{z}_x)\right)\right]
\end{equation}

\noindent with $d$ being the domain label, $d=1$ for real radiographs and $d=0$ for synthetic DRRs. The negated gradient forces the radiograph encoder to produce features that are maximally confusing to $D_x$, yielding domain-invariant representations without any modification to the standard training loop.
The reversal strength is fixed at $\alpha = 0.1$ throughout training. The complete pretraining objective is:

\begin{equation}
    \mathcal{L} = \mathcal{L}_{\text{ct-text}} + \mathcal{L}_{\text{cxr-text}} 
    + \lambda\mathcal{L}_{\text{text-bridge}} + \mu\mathcal{L}_{\text{adv}}
\end{equation}
\noindent \revision{where $\lambda = 0.25$ and $\mu = 0.1$ are weighting coefficients controlling the contribution of the text-bridge term and the adversarial term, respectively, relative to the unweighted $\mathcal{L}_{\text{ct-text}}$ and $\mathcal{L}_{\text{cxr-text}}$ terms, chosen empirically}.

\section{Methodology}
\label{s.methodology}
\begin{figure}[ht!]
    \centering
    \includegraphics[width=0.87\linewidth]{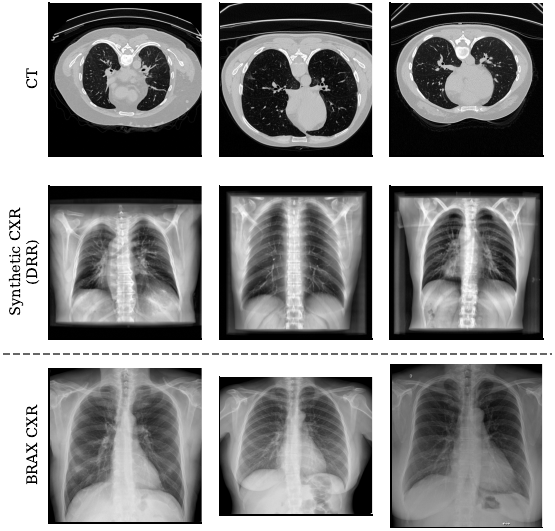}
    \caption{The top two rows show paired examples from the CT-RATE dataset: axial CT slices (top) and their corresponding digitally reconstructed radiographs (DRRs, middle), which serve as synthetic CXR proxies during training. The bottom row shows representative real CXR images from the BRAX dataset, used for evaluation.}
    \label{fig:dataset_comparison}
\end{figure}

Pretraining is performed on a subsample of CT-RATE~\cite{hamamci2024developing} comprising 10,000 patients with paired CT volumes, DRRs extracted using DiffDRR~\cite{gopalakrishnan2022fast}, and shared radiology reports obtained at the same clinical visit. Downstream evaluation is conducted on BRAX~\cite{reis2022brax}, a Brazilian chest radiograph dataset of 40,967 images labeled for 14 pathological findings\revision{, as shown in Figure~\ref{fig:dataset_comparison}}. Three classes are excluded from all experiments: Edema, Pleural Other, and Support Devices, which have zero positives across all splits. Uncertain labels are handled with the U-Zeros strategy~\cite{irvin2019chexpert}, mapping all unlabelled entries to negative with full loss weight. \revision{All baselines, including those in Table~\ref{tab:zeroshot_main}, are evaluated on this same test split.}

Zero-shot classification is performed by computing cosine similarities between each test image embedding and text prompt embeddings for each of the eleven pathology classes, with AUC-ROC and Average Precision reported directly without any learned head. We additionally evaluate the pretrained radiograph encoder through a two-stage fine-tuning protocol in which the encoder is first kept frozen while only a classification head is trained, then unfrozen at a lower learning rate for full model adaptation~\cite{kumar2022fine}. \revision{This stage is supervised with categorical BRAX labels and doesn't involve the text encoders, so the pre-training/fine-tuning text-domain shift does not affect it, as opposed to the zero-shot scenario.}

To isolate the contribution of each component, we evaluate eight pretraining configurations obtained by systematically combining three independent axes: whether CT volume embeddings are included as a direct prior, whether the text bridge loss is active, and whether gradient reversal is applied for synthetic-to-real domain adaptation. An important detail to notice is that the text bridge loss and the CT Prior are distinct mechanisms, the former aligns the two text encoder spaces to induce indirect cross-modal correspondence, while the latter introduces direct image-level CT-to-CXR alignment. The full set of variants is described in Section~\ref{s.results}.

All experiments are conducted on a server equipped with an NVIDIA A2 (16GB), 384GB of RAM, and an Intel Xeon Silver 4310 @ 2.10GHz. Pretraining runs for 5 epochs with a batch size of 16 and a learning rate of $3\times10^{-4}$. Fine-tuning on BRAX runs for 30 epochs under the same batch size. The encoder body is optimized with the AdamW optimizer, and the focal loss~\cite{lin2017focal}.

\section{Results}
\label{s.results}
The central hypothesis of this work is that a shared radiology report provides a sufficient semantic bridge to propagate volumetric CT semantics into a radiograph encoder, without requiring direct image-to-image alignment across modalities. The ablation results in Table~\ref{tab:ablation} offer a controlled test of this hypothesis by progressively activating each component of the framework.

\begin{table}[ht!]
\centering
\caption{Component ablation across zero-shot and fine-tuned settings. Bold denotes the best result per column.}
\label{tab:ablation}
\setlength{\tabcolsep}{5pt}
\resizebox{\linewidth}{!}{%
\begin{tabular}{l cccc cc cc}
\toprule
\multirow{2}{*}{Method}
  & \multicolumn{4}{c}{Components}
  & \multicolumn{2}{c}{Zero-Shot}
  & \multicolumn{2}{c}{Fine-tuned} \\
\cmidrule(lr){2-5}\cmidrule(lr){6-7}\cmidrule(lr){8-9}
 & \rotatebox{45}{CT Prior\;\;}
 & \rotatebox{45}{Text Anchor\;\;}
 & \rotatebox{45}{Bridge\;\;}
 & \rotatebox{45}{Synth.\ Adapt.\;\;}
 & AUC & mAP & AUC & mAP \\
\midrule
CXR-CLIP~\cite{you2023cxr} (Baseline)                                   &            &            &            &            & 0.6026          & 0.6578          & 0.7175          & 0.7588 \\
+ Text Anchor                              &            & \checkmark &            &            & 0.5841          & 0.6585          & 0.7230          & 0.7707 \\
+ CT Prior                                 & \checkmark &            &            &            & 0.5451          & 0.6209          & 0.7064          & 0.7643 \\
+ CT Prior \& Text Anchor                  & \checkmark & \checkmark &            &            & 0.5582          & 0.6230          & 0.7314          & 0.7661 \\
+ Bridge                                   & \checkmark & \checkmark & \checkmark &            & 0.5917          & 0.6465          & \textbf{0.7511} & \textbf{0.7752} \\
\midrule
+ Text Anchor + Synth.\ Adapt.             &            & \checkmark &            & \checkmark & 0.5211          & 0.6315          & 0.7267          & 0.7683 \\
+ CT Prior + Synth.\ Adapt.               & \checkmark &            &            & \checkmark & 0.5833          & 0.6329          & 0.7378          & 0.7747 \\
+ CT Prior \& Text Anchor + Synth.\ Adapt. & \checkmark & \checkmark &            & \checkmark & 0.6385          & 0.6694          & 0.7413          & 0.7694 \\
Full Model \textit{(Ours)}                 & \checkmark & \checkmark & \checkmark & \checkmark & \textbf{0.6416} & \textbf{0.6744} & 0.7503          & \textbf{0.7752} \\
\bottomrule
\end{tabular}
}
\end{table}

The first observation is that CT Prior alone is detrimental in the zero-shot setting, with AUC dropping from $0.6026$ to $0.5451$ relative to CXR-CLIP. This confirms that direct image-level alignment between CT volumes and synthetic DRRs is ill-posed, since the two modalities differ fundamentally in dimensionality, contrast formation, and noise characteristics, making direct embedding correspondence an unreliable training signal. The Text Anchor alone goes in a different direction since it results in consistent fine-tuned gains over CXR-CLIP, with mAP improving from $0.7588$ to $0.7707$, but does not recover zero-shot AUC, suggesting it acts as a within-modality regularizer rather than a cross-modal bridge on its own.

\begin{table*}[ht!]
\centering
\caption{Per-class AUC on the BRAX dataset under fine-tuned scenario. All configurations are built on top of CXR-CLIP~\cite{you2023cxr}. Bold denotes the best result per pathology class.}
\label{tab:ft_perclass_auc}
\resizebox{\linewidth}{!}{%
\begin{tabular}{l cccccccccccc}
\toprule
Method
  & \rotatebox{45}{No Finding\;\;}
  & \rotatebox{45}{Enl.\ Cardiom.\;\;}
  & \rotatebox{45}{Cardiomegaly\;\;}
  & \rotatebox{45}{Lung Lesion\;\;}
  & \rotatebox{45}{Lung Opacity\;\;}
  & \rotatebox{45}{Consolidation\;\;}
  & \rotatebox{45}{Pneumonia\;\;}
  & \rotatebox{45}{Atelectasis\;\;}
  & \rotatebox{45}{Pneumothorax\;\;}
  & \rotatebox{45}{Pleural Effusion\;\;}
  & \rotatebox{45}{Fracture\;\;} \\
\midrule
CXR-CLIP~\cite{you2023cxr}
  & 0.7938 & 0.5963 & 0.9404 & 0.5689 & 0.5665 & 0.4309
  & 0.7323 & 0.7418 & 0.6481 & 0.9646 & 0.9086 \\
\midrule
CXR-CLIP + Text Anchor
  & 0.8015 & 0.6161 & 0.9427 & 0.5187 & 0.5438 & 0.4354
  & 0.7997 & 0.7899 & 0.6185 & 0.9667 & 0.9197 \\
CXR-CLIP + CT Prior
  & 0.7938 & 0.6384 & 0.9444 & 0.4332 & 0.5423 & 0.3942
  & 0.7710 & 0.7639 & 0.6093 & 0.9602 & 0.9203 \\
CXR-CLIP + CT Prior \& Text Anchor
  & 0.7967 & 0.7389 & 0.9434 & 0.4612 & 0.5317 & \textbf{0.5148}
  & 0.7273 & 0.7861 & 0.6537 & 0.9607 & \textbf{0.9304} \\
CXR-CLIP + Bridge
  & 0.8091 & \textbf{0.7891} & 0.9459 & 0.5301 & 0.5802 & 0.4831
  & \textbf{0.8182} & 0.7563 & 0.6537 & \textbf{0.9691} & 0.9268 \\
\midrule
CXR-CLIP + Text Anchor + Synth.\ Adapt.
  & 0.8026 & 0.6463 & 0.9456 & 0.5047 & 0.5509 & 0.4543
  & 0.8047 & 0.7848 & 0.6130 & 0.9654 & 0.9211 \\
CXR-CLIP + CT Prior + Synth.\ Adapt.
  & 0.7910 & 0.7026 & 0.9429 & 0.5107 & \textbf{0.6264} & 0.4560
  & 0.7727 & \textbf{0.8101} & 0.6259 & 0.9542 & 0.9231 \\
CXR-CLIP + CT Prior \& Text Anchor + Synth.\ Adapt.
  & 0.7882 & 0.7358 & 0.9419 & 0.5020 & 0.6209 & 0.4741
  & 0.7929 & 0.7892 & 0.6296 & 0.9567 & 0.9225 \\
Full Model \textit{(Ours)}
  & \textbf{0.8107} & 0.7548 & \textbf{0.9475} & \textbf{0.5862} & 0.5708 & 0.4728
  & 0.7879 & 0.7829 & \textbf{0.6556} & \textbf{0.9691} & 0.9147 \\
\bottomrule
\end{tabular}}
\end{table*}


In contrast, the bridge mechanism consistently improves downstream adaptation. The CXR-CLIP + Bridge variant achieves the best fine-tuned AUC of $0.7511$ and mAP of $0.7752$ among all variants, isolating the bridge as the primary mechanism through which volumetric semantics propagate into the radiograph encoder. By forcing the CT-aligned and CXR-aligned text encoders to agree on the same shared report, the bridge induces semantic correspondence between the two image embedding spaces without requiring direct cross-modal image comparability.

\begin{table}[ht!]
\centering
\caption{Fine-tuned evaluation on the BRAX dataset split. Bold denotes the best result per metric.}
\label{tab:ft_main}
\resizebox{\linewidth}{!}{%
\begin{tabular}{l cc}
\toprule
Method & mAP & AUC \\
\midrule
CXR-CLIP~\cite{you2023cxr}                                     & 0.7588          & 0.7175 \\
\midrule
CXR-CLIP + Text Anchor                               & 0.7707          & 0.7230 \\
CXR-CLIP + CT Prior                                  & 0.7643          & 0.7064 \\
CXR-CLIP + CT Prior \& Text Anchor                   & 0.7661          & 0.7314 \\
CXR-CLIP + Bridge                                    & \textbf{0.7752} & \textbf{0.7511} \\
\midrule
CXR-CLIP + Text Anchor + Synth.\ Adapt.              & 0.7683          & 0.7267 \\
CXR-CLIP + CT Prior + Synth.\ Adapt.                 & 0.7747          & 0.7378 \\
CXR-CLIP + CT Prior \& Text Anchor + Synth.\ Adapt.  & 0.7694          & 0.7413 \\
Full Model \textit{(Ours)}                          & \textbf{0.7752} & 0.7503  \\
\bottomrule
\end{tabular}}
\end{table}

A second, independent problem emerges from the pretraining data itself. Since CT-RATE radiographs are synthetic DRRs, the pretrained encoder is exposed exclusively to a distribution that differs from real clinical radiographs in contrast, texture, and acquisition characteristics. \revision{Comparing with and without Synth. Adapt. scenarios in Table~\ref{tab:ablation} shows that zero-shot AUC improves consistently in every variant, with the largest gain observed for CXR-CLIP + CT Prior \& Text Anchor, rising from $0.5582$ to $0.6385$. This confirms that the synthetic-to-real domain gap is a source of zero-shot degradation, and that gradient reversal effectively produces domain-invariant features that transfer to real CXR benchmarks.}

The per-class breakdown in Table~\ref{tab:ft_perclass_auc} contextualizes where volumetric supervision helps most. CXR-CLIP + Bridge leads on Enlarged Cardiomediastinum, Pneumonia, and Pleural Effusion, pathologies with well-defined 3D correlates in CT, while Cardiomegaly and Fracture remain strong across all variants, indicating these classes are well-captured by the CXR-CLIP backbone regardless of privileged supervision. Lung Lesion and Consolidation remain the most challenging across all configurations, which we attribute to their high intra-class variability and sensitivity to differences in acquisition protocols between CT-RATE and BRAX.

The synthetic-to-real domain gap, previously discussed, is attenuated under fine-tuning, as shown in Table~\ref{tab:ft_main}, where downstream adaptation on BRAX partially compensates for the domain gap regardless of pretraining alignment, which suggests that Synth. Adapt. is most critical in the zero-shot regime, where no labeled target data is available.

\begin{table}[ht!]
\centering
\caption{Zero-shot evaluation on the BRAX test split. Top: baselines from the literature. Bottom: ablated configurations built on CXR-CLIP~\cite{you2023cxr}. Bold denotes the best result per metric.}
\label{tab:zeroshot_main}
\resizebox{\linewidth}{!}{%
\begin{tabular}{l cc}
\toprule
Method & mAP & AUC \\
\midrule
MedGemma~\cite{sellergren2026medgemma}  & 0.1060 & 0.5155 \\
MedCLIP~\cite{wang2022medclip}   & 0.5950 & 0.4206 \\
BiomedVLP-CXR~\cite{boecking2022making}    & 0.6441 & 0.5798 \\
BioViL-T~\cite{bannur2023biovilt}  & 0.6649 & 0.6118 \\
CXR-CLIP~\cite{you2023cxr}   & 0.6578 & 0.6026 \\
\midrule
CXR-CLIP + Text Anchor                               & 0.6585          & 0.5841 \\
CXR-CLIP + CT Prior                                  & 0.6209          & 0.5451 \\
CXR-CLIP + CT Prior \& Text Anchor                   & 0.6230          & 0.5582 \\
CXR-CLIP + Bridge                                    & 0.6465          & 0.5917 \\
CXR-CLIP + Text Anchor + Synth.\ Adapt.              & 0.6315          & 0.5211 \\
CXR-CLIP + CT Prior + Synth.\ Adapt.                 & 0.6329          & 0.5833 \\
CXR-CLIP + CT Prior \& Text Anchor + Synth.\ Adapt.  & 0.6694          & 0.6385 \\
Full Model \textit{(Ours)}                          & \textbf{0.6744} & \textbf{0.6416} \\
\bottomrule
\end{tabular}}
\end{table}

Overall, the Full Model achieves the best zero-shot performance among the evaluated baselines, including BioViL-T on both mAP $0.6744$ against $0.6649$ and AUC $0.6416$ against $0.6118$ as shown in Table~\ref{tab:zeroshot_main}. Under fine-tuning, CXR-CLIP + Bridge without adaptation remains the strongest in terms of AUC, a trade-off consistent with gradient reversal, discarding domain-specific cues that, while introduced by synthetic DRRs, carry a discriminative signal useful after fine-tuning on real radiographs.

\section{Conclusion}
\label{s.conclusion}
This work presents a tri-modal contrastive pretraining framework that employs CT as privileged training supervision for chest radiograph representation learning. The central finding is that a shared radiology report provides a sufficient semantic bridge to propagate volumetric CT semantics into a radiograph encoder without requiring direct image-to-image alignment across modalities, a comparison that is fundamentally ill-posed given the dimensional and contrast differences between CT volumes and chest radiographs. The ablation study confirms that the bridge loss is the critical component, with CT Prior alone being detrimental in the zero-shot setting and the full bridge achieving the best fine-tuned performance. A domain-adversarial correction for the distributional gap introduced by synthetic DRRs during pretraining further recovers zero-shot generalization, with consistent AUC gains across all configurations and negligible impact on fine-tuned performance, suggesting that the two components address largely orthogonal problems.

The proposed model establishes a new zero-shot state-of-the-art result on BRAX, surpassing BioViL-T and all other published baselines under both mAP and AUC, while the bridge-only variant achieves the strongest fine-tuned AUC, \revision{revealing the known tension between domain invariance and discriminative specificity in adversarial training.} Future work will explore scaling the pretraining corpus beyond the 10,000-patient CT-RATE subsample used here, \revision{a sensitivity analysis of $\lambda$ and $\mu$,} extending the framework to non-DRR synthetic radiograph generation strategies, and investigating whether augmentation-based DRR rendering, in which it is possible to vary projection angles, noise profiles, and contrast parameters to produce multiple synthetic CXR views per CT volume, can enrich the contrastive pretraining signal and improve generalization to real radiograph acquisition protocols.

\section*{Acknowledgment}

\iffinal
The authors are grateful to the São Paulo Research Foundation (FAPESP) grants 2013/07375-0, 2023/14427-8, 2023/12830-0, 2024/00117-0, 2024/22853-0, 2025/07171-2, to the Brazilian National Council for Scientific and Technological Development (CNPq) grant 400756/2024-2, and to the Petrobras grant 2023/00466-1.
\else
Hidden for blind review.
\fi
\bibliographystyle{IEEEtran}
\bibliography{example}
\end{document}